\documentclass[10pt,twocolumn]{article}
\usepackage[letterpaper,top=0.75in,bottom=0.9in,left=0.65in,right=0.65in,columnsep=0.25in]{geometry}
\usepackage{amsmath,amsthm,amssymb}
\usepackage{txfonts}
\usepackage[T1]{fontenc}
\usepackage{microtype}
\usepackage{booktabs,array}
\usepackage[font=footnotesize,labelsep=period]{caption}
\usepackage{titlesec}
\usepackage{enumitem}
\usepackage{graphicx}
\usepackage{flushend}
\usepackage{cite}
\usepackage[hidelinks]{hyperref}

\makeatletter
\newcommand{\bstctlcite}[1]{%
  \if@filesw\immediate\write\@auxout{\string\citation{#1}}\fi}
\makeatother

\renewcommand{\thesection}{\Roman{section}}
\renewcommand{\thesubsection}{\Alph{subsection}}
\titleformat{\section}{\centering\normalsize\scshape}{\thesection.}{0.5em}{}
\titlespacing*{\section}{0pt}{1.2ex plus .4ex}{0.8ex}
\titleformat{\subsection}{\normalsize\itshape}{\thesubsection.}{0.5em}{}
\titlespacing*{\subsection}{0pt}{1ex plus .3ex}{0.5ex}

\newtheorem{theorem}{Theorem}
\newtheorem{proposition}{Proposition}
\newtheorem{corollary}{Corollary}
\theoremstyle{remark}

\newcommand{\R}{\mathbb R}
\newcommand{\SO}{\mathrm{SO}(3)}
\newcommand{\SE}{\mathrm{SE}(3)}
\newcommand{\Sym}{\mathbb S}
\newcommand{\Rt}{\tilde R}
\newcommand{\tlt}{\tilde t}
\newcommand{\yes}{$\checkmark$}
\newcommand{\no}{$\times$}

\title{\vspace{-1.5em}\Large Skip the Calibration Dance: Targetless Multi-Eye\\ Hand-Eye Calibration from Routine Robot Motion\vspace{-0.4em}}
\author{Baoshan~Song, Yuxuan~Zhou, Kiran~Singh, Li-Ta~Hsu and~Matthew~Giamou%
\thanks{Baoshan Song and Li-Ta Hsu are with the Department of Aeronautical and Aviation Engineering, The Hong Kong Polytechnic University, Hong Kong SAR, China.}%
\thanks{Yuxuan Zhou is with School of Geodesy and Geomatics, Wuhan University, Wuhan, China.}%
\thanks{Kiran Singh and Matthew Giamou are with Autonomous Robotics and Convex Optimization Laboratory, Department of Computing and Software, McMaster University, Hamilton, ON, Canada .}%
\thanks{Corresponding author: Matthew Giamou (e-mail: giamoum@mcmaster.ca).}}

\date{\vspace{-2em}}

\begin{document}
\bstctlcite{IEEE:ReferenceStyle}
\pagestyle{empty}
\maketitle
\thispagestyle{empty}

\noindent{\bfseries\textit{Abstract.} Feed-forward reconstruction models turn
ordinary robot images into camera poses and dense geometry, which puts
targetless calibration from routine motion within reach. Robots still need
camera extrinsics to express these reconstructions in their metric frame, and
routine motion yields short segments with independent unknown scales that are
often insufficient for calibration on their own. Multi-eye multi-scale hand-eye calibration
(MEMS-HEC) pools them in a relative-pose graph. We estimate rotations with a
semidefinite relaxation, then translations and scales with an exact convex
program, and check optimality at each stage. A rank and null-space test shows
which parameters the pooled data determine, and every remaining ambiguity is a
rigid shift or an enlargement about a point that the robot motion keeps fixed. Relative to the better single-scale baseline for each
dataset and metric, MEMS-HEC reduces mean rotation error by 73\% to 78\%
and mean translation error by 98\% in Gazebo, 72\% on EuRoC, and 9\% on
AUTOLab~01. On AUTOLab~01, the rotation SDP certified the global optimum
to numerical tolerance. Three of 100 random starts of the local solver
converged to strict suboptimal minima of the same objective.}

\section{Introduction}

Embodied robots increasingly perceive the world through many cameras at once.
Humanoids carry head, chest, and wrist cameras, quadrupeds carry cameras around
their bodies, and mobile manipulators combine wrist and external views.
Feed-forward reconstruction models can now recover camera poses and dense
geometry from these images, often without known
intrinsics~\cite{dust3r,vggt,vggtslam}. A reconstruction becomes useful for
action only when it is expressed in the robot's metric frame, because a grasp
point or a foothold must be located in meters relative to the body. This
conversion requires the pose of each camera relative to the link it is mounted
on, which we call its \emph{extrinsic}. The same models also open a route to
these extrinsics without a target. Every robot that moves already records the
images they need, so routine operation could replace a dedicated calibration
routine. Each reconstruction, however, comes in its own frame and at its own
unknown scale, and routine motion splits the data into many such pieces that are
often too weak on their own. Turning feed-forward reconstructions into a
reliable targetless calibration is the problem we address. Embodied AI now depends on these extrinsics
at scale. Large datasets are recorded on multi-camera platforms, from mobile
manipulators with wrist and external cameras in DROID~\cite{droid} to humanoids
in AgiBot World~\cite{agibot}, and 3D policies such as DP3~\cite{dp3} act on
point clouds that must be placed in the robot frame. Their shipped calibrations
are often imperfect, and DROID later released more accurate extrinsics for only
part of its episodes~\cite{droid,depthworld}.

Current practice obtains the extrinsics in two ways. The first relies on a
known target. Kalibr calibrates multi-camera rigs from a target that all cameras
observe~\cite{kalibr}, legged robots observe a fiducial marker mounted on a limb
through the kinematic chain~\cite{reinke2018}, and humanoids observe features on
their own wrists while moving the head~\cite{birbach2015}. The second approach removes the target and calibrates from the
robot's own motion. Early eye-to-eye methods calibrate non-overlapping camera
rigs from the per-camera structure-from-motion of each camera~\cite{esquivel2007},
iKalibr calibrates inertial multi-sensor systems with continuous-time
optimization~\cite{ikalibr}, CamOdoCal combines per-camera monocular visual odometry with
wheel odometry for vehicle rigs~\cite{camodocal}, and OmniCalib recently
calibrated a humanoid from robot-native motion, including
walking~\cite{omnicalib}. Both methods solve local nonlinear least-squares
problems, which leaves two questions open. The first is whether the estimate is
optimal, because a local solver depends on its initialization and cannot
certify its result. The second is whether the data are sufficient. Local
conditioning flags weak directions but does not say which motion would fix
them.
OmniCalib, for example, keeps the head-camera translations at their CAD values
because its walking data do not support a reliable estimate~\cite{omnicalib}.

\begin{figure*}[t]
\centering
\includegraphics[width=0.85\textwidth]{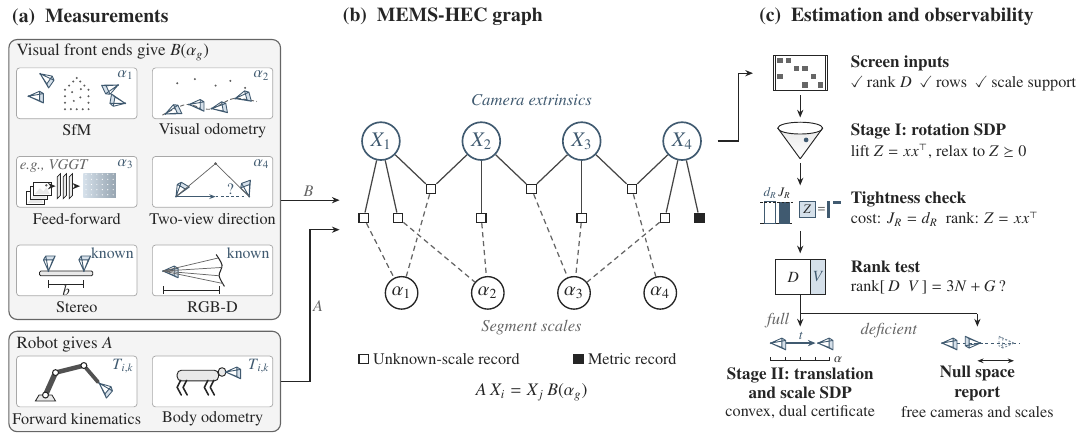}
\caption{Overview of MEMS-HEC. (a)~Segments from different front ends carry
their own scales, while stereo, depth, and forward kinematics are metric.
(b)~Each relative pose connects its cameras and segment scale. (c)~Inputs are
screened, Stage~I relaxes the rotation problem, a cost and rank check confirms
that the relaxation is tight, and the rank test of Theorem~\ref{thm:obs} either
passes to the Stage~II translation and scale SDP or names the free cameras
and scales.}
\label{fig:framework}
\end{figure*}

Hand-eye calibration (HEC) offers a principled way to calibrate from motion,
and it has been extended in several directions (Table~\ref{tab:related}).
Standard HEC solves $AX=XB$ for one metric
sensor~\cite{tsai1989,shiu1989,park1994,daniilidis1999,strobl2006}, and global
methods solve it with polynomial optimization~\cite{heller2014} or with
certifiable semidefinite relaxations~\cite{giamou2019}. Monocular HEC adds one
unknown scale shared by all measurements. Andreff et al.~\cite{andreff2001}
classified the motions that make this scale observable, and
Wise et al.~\cite{wise2020} later solved the problem with a certifiably optimal
semidefinite relaxation. Multi-scale HEC assigns a separate scale to each
segment~\cite{wodtko2021}, and a local Gauss-Helmert solver extends this to
several unscaled and metric sensors~\cite{colakovic2025}. Multi-eye formulations couple several
cameras. Wang et al.~\cite{wang2022} use cross-camera constraints with metric
inputs, and Wise et al.~\cite{wise2026} certify multi-sensor robot-world
calibration from absolute poses $A_iX=YB_i$, with identifiability proved for the
metric case. More recent methods combine robot kinematics with foundation-model
reconstructions~\cite{calib3r,anchorhec}. When several cameras carry
independent segment scales, none of these methods certifies its estimate or
gives an exact test of which cameras and scales the pooled data determine.

\begin{table}[t]
\caption{Comparison with prior motion-based calibration}
\label{tab:related}
\centering\footnotesize
\setlength{\tabcolsep}{1.9pt}
\begin{tabular}{@{}lccccccc@{}}
\toprule
 & Pose & Multi- & Cross- & Unknown & Prob. & Global/ & Scale \\
Work & type & cam. & cam. & scales & model & certif. & observ. \\
\midrule
Andreff~\cite{andreff2001}         & rel. & \no  & \no  & shared   & \no  & \no  & \yes \\
Heller~\cite{heller2014}           & both & \no  & \no  & metric   & \no  & \yes & n/a \\
Giamou~\cite{giamou2019}           & rel. & \no  & \no  & metric   & \no  & \yes & n/a \\
Wise~\cite{wise2020}               & rel. & \no  & \no  & shared   & \no  & \yes & \no \\
Wodtko~\cite{wodtko2021}           & rel. & \no  & \no  & per seg. & \no  & \yes & \no \\
\v{C}olakovi\'{c}~\cite{colakovic2025}     & rel. & \yes & \no  & per seg. & \yes & \no  & \no \\
Esquivel~\cite{esquivel2007}       & rel. & \yes & \no  & per cam. & \no  & \no  & partial \\
CamOdoCal~\cite{camodocal}         & rel. & \yes & \yes & per cam. & BA   & \no  & \no \\
Wang~\cite{wang2022}               & rel. & \yes & \yes & metric   & \no  & \no  & n/a \\
Wise~\cite{wise2026}               & abs. & \yes & \yes & shared   & \yes & \yes & \no$^{\ast}$ \\
OmniCalib~\cite{omnicalib}         & rel. & \yes & \yes & per cam. & \no  & \no  & local$^{\ddagger}$ \\
\midrule
\textbf{Ours}                      & rel. & \yes & \yes & per seg. & \yes & \yes$^{\dagger}$ & \yes \\
\bottomrule
\end{tabular}\\[2pt]
\parbox{\columnwidth}{\scriptsize $^{\ast}$Identifiability proved for the
metric case. $^{\ddagger}$Numerical Hessian rank at the estimate.
$^{\dagger}$Rotations in Stage~I, translations and scales in Stage~II. BA:
bundle adjustment. n/a: no unknown scale.}
\end{table}

This multi-eye multi-scale setting is exactly what routine motion produces. A
humanoid that walks, turns its head, and reaches yields many short segments,
each with its own scale and each typically degenerate, since walking mainly
excites yaw and a head turn a single axis. With known scales, identifiability is
all-or-nothing on a connected graph~\cite{wise2026}, but unknown scales break
this propagation. A segment that relates two cameras moving parallel to their
baseline cannot separate the baseline length from its scale, so one camera can
be unique while the other slides (Corollary~\ref{cor:suff}d), and the solver
still returns a plausible estimate.

We propose MEMS-HEC to answer both open questions in this setting. Our
hypothesis is that independently scaled routine segments from several cameras
can be pooled into a calibration with a certificate of optimality, and that an
exact linear-algebraic test decides whether the pool suffices. We make four
contributions.
\begin{enumerate}[leftmargin=1.3em,itemsep=1pt,topsep=2pt]
\item \textbf{MEMS-HEC framework.} A probabilistic relative-pose graph for
multi-eye multi-scale hand-eye calibration over all extrinsics and segment scales that accepts metric and up-to-scale segments from
any front end.
\item \textbf{Certifiable estimation.} A semidefinite relaxation for rotations
and an exact convex program for translations and scales, each returning an
optimality certificate.
\item \textbf{Observability of pooled routine data.} An exact test, together
with a proof that every ambiguity is a rigid shift or an enlargement about a
point that the robot motion keeps fixed. It explains why degenerate segments
add up, recovers the metric and shared-scale
results~\cite{shah2013,andreff2001,wise2026}, and names the data to collect when
the pool is insufficient.
\item \textbf{Preliminary validation.} Gazebo and EuRoC quantify the accuracy
gains from pooling. On AUTOLab~01, we measure errors on real images and test
whether local optimization reaches the certified rotation cost.
\end{enumerate}

\section{Multi-Eye Multi-Scale Hand-Eye Calibration}

MEMS-HEC treats calibration as a graph problem. The nodes are the camera
extrinsics and the scales of the visual segments, and each relative-pose
measurement adds a factor that links them.

\subsection{Relative-pose graph}
Each camera $i$ has a fixed mounting transform $X_i\in\SE$ from the camera to
its carrier link. Cameras on the same link share a carrier, and cameras on
different links use their own forward kinematics. The metric pose $T_{i,k}$
maps the carrier of camera $i$ at time $k$ to a common robot frame, so the
camera pose at that time is $T_{i,k}X_i$. A \emph{record} on edge $e=(i,j)$
relates camera $i$ at time $k$ to camera $j$ at time $\ell$. Writing
$A_{e,k\ell}=T_{j,\ell}^{-1}T_{i,k}$ and taking the relative camera pose cancels
the common frame, which gives
\begin{equation}\label{eq:model}
A_{e,k\ell}\,X_i = X_j\,B_{e,k\ell}(\alpha),\qquad
t_{B}(\alpha)=\alpha_{g(e,k,\ell)}\,t_{B}.
\end{equation}
A record with $i=j$ is ordinary hand-eye motion. A record between two cameras
on the same link at the same instant has $A=I$, so it relates the two mounts
directly through their visual baseline. Cross-camera records may also connect
different times. Because reversing a record inverts both relative poses, the
graph can be treated as undirected, with parallel edges and self-loops.

The carrier poses $T_{i,k}$ come from the robot itself. On a fixed-base arm they
are the forward kinematics of the link that holds the camera. On a humanoid or a
quadruped, a head camera rides on the neck link and a wrist camera on the
forearm, so a record between them at one instant uses only the joint encoders
along the chain that connects the two links. A record of one camera across time
additionally needs the motion of the base, which legged odometry or a motion
capture system provides. Only relative carrier motion enters
\eqref{eq:model}, so the choice of the common robot frame never affects the
calibration. This is what allows records from different links, robot states,
and times to share one graph.

\subsection{Segments and scale groups}
The front end supplies $B$ in native visual units. When it reports poses in a
common reconstruction frame, we compose two of them to obtain $B$, which cancels
the arbitrary origin and orientation of that reconstruction. The translation of
$B$ still has to be converted to meters by a multiplier $\alpha_g\ge0$. A
\emph{scale group} $g$ collects the records that share one translation unit.
Records from one reconstruction therefore share a scale even across cameras,
while independent reconstructions and two-view translations known only up to
direction receive separate scales. Metric records use a known multiplier.

Routine motion maps onto this structure directly. A walk seen by the head camera
forms one segment, a joint reconstruction of head and wrist images forms another
that spans both cameras, and each later reach opens a new group. Stereo or depth
cameras add metric records that anchor the scale.

We write $N$ for the number of cameras, $G$ for the number of unknown scale
groups, and $K$ for the number of records. The unknowns are the extrinsics
$X_i=(R_{X_i},t_{X_i})\in\SE$ with $R_{X_i}\in\SO$ and $t_{X_i}\in\R^3$, and
the scales $\alpha\in\R^G$ with $\alpha\ge0$.

\subsection{Residuals and likelihood}
The two parts of each relative pose behave differently. The rotation of $B$ is
free of scale and is usually the most accurate output of a visual front end,
whereas its translation is known only in native units. We therefore model the
two parts separately. For a single record we drop the indices $e,k,\ell$, and a tilde marks a
measurement. Given $R_A$, the visual rotation follows an isotropic matrix
Langevin model~\cite{wise2026},
$\Rt_B\sim\mathrm{Lang}(R_{X_j}^\top R_A R_{X_i},\kappa)$. Because
$\|U-V\|_F^2=6-2\,\mathrm{tr}(U^\top V)$ on $\SO$, the negative log-likelihood of
this model is a squared Frobenius norm of the residual
$E_R = R_AR_{X_i}-R_{X_j}\Rt_B\in\R^{3\times3}$. For translation we fix the rotations and the
native visual vector $\tlt_B\in\R^3$ and model the metric measurement with isotropic
Gaussian noise of standard deviation $\sigma$. Multiplying by $R_{X_j}$
preserves the norm and yields the residual $e_t\in\R^3$,
\begin{equation}\label{eq:et}
e_t = \alpha_g R_{X_j}\tlt_B-\bigl(R_A t_{X_i}+\tlt_A-t_{X_j}\bigr).
\end{equation}
Once the rotations are known, \eqref{eq:et} is linear in $t_{X_i}$,
$t_{X_j}$, and $\alpha_g$. With independent noise at fixed
levels, the negative log-likelihood is, up to constants,
\begin{equation}\label{eq:nll}
J_R=\tfrac12\sum\kappa\,\|E_R\|_F^2,\qquad
J_t=\tfrac12\sum\sigma^{-2}\|e_t\|_2^2 .
\end{equation}

\section{Two-Stage Certifiable Estimation}

The rotation residual $E_R$ does not involve translation or scale, whereas the
translation residual \eqref{eq:et} contains the product of a mounting rotation
and a scale. We therefore estimate the rotations first from $J_R$. Once they are
fixed in Stage~II, the vector that multiplies each scale is known and $J_t$
becomes convex.

\subsection{Stage I: rotation QCQP and SDP}
Stack the column-vectorized rotations in $r\in\R^{9N}$ and let
$S_i\in\{0,1\}^{9\times9N}$ select the nine entries of camera $i$. We write
$\Sym^n$ for the symmetric $n\times n$ matrices. The identity
$\mathrm{vec}(PYQ)=(Q^\top\!\otimes P)\,\mathrm{vec}(Y)$ turns each rotation
record $e$ into the block row $M_e\in\R^{9\times9N}$,
\begin{equation}
M_e=\sqrt{\kappa_e}\,\bigl[(I_3\otimes R_{A_e})S_i-(\Rt_{B_e}^\top\otimes I_3)S_j\bigr],
\end{equation}
so that $\mathrm{vec}(\sqrt{\kappa_e}E_{R,e})=M_er$ and $J_R=r^\top Q_R r$ with $Q_R=\tfrac12\sum_e M_e^\top M_e\in\Sym^{9N}$. To
write the rotation constraints as quadratics, we introduce a homogenizing
variable $s$. Every rotation then satisfies row and column orthogonality with
right-hand side $s^2I_3$ and the cyclic column products
$R^{(1)}\!\times R^{(2)}=sR^{(3)}$, together with $s^2=1$. With
$x=[r^\top,s]^\top\in\R^{9N+1}$, the problem becomes the QCQP $\min_x x^\top\bar Q_R x$
s.t.\ $x^\top H_q x=b_q$ for $q=1,\dots,m$, where $\bar Q_R=\mathrm{diag}(Q_R,0)$, $H_q\in\Sym^{9N+1}$, and $b_q\in\R$.
Lifting $Z=xx^\top\in\Sym^{9N+1}$ and dropping the rank-one constraint gives the SDP
\begin{equation}\label{eq:sdpR}
\min_{Z\succeq 0}\ \mathrm{tr}(\bar Q_R Z)\quad\text{s.t.}\quad \mathrm{tr}(H_qZ)=b_q\ \ \forall q.
\end{equation}
We check $\mathrm{rank}(Z^\star)=1$, factor the lift, and divide its factor
by $s$ to recover the rotations. Any feasible rotations
$\hat R$ give the upper bound $J_R(\hat R)$, and any dual vector $\lambda\in\R^m$ with
$H_L(\lambda)=2(\bar Q_R-\sum_q\lambda_qH_q)\succeq 0$ gives the lower bound
$d_R=b^\top\lambda$. We report the relative gap
\begin{equation}\label{eq:gapR}
\gamma_R=\frac{J_R(\hat R)-d_R}{\max\{1,|J_R(\hat R)|\}},
\end{equation}
and test $\gamma_R=0$ and $\lambda_{\min}(H_L)\ge0$ within numerical tolerance.
At zero gap we certify uniqueness by checking that $H_L$ has a one-dimensional
null space. Complementarity $\mathrm{tr}(H_L Z)=0$ confines all optimal lifts to
this line, and $Z_{ss}=1$ fixes their normalization.

\begin{figure*}[t]
\centering
\includegraphics[width=0.89\textwidth]{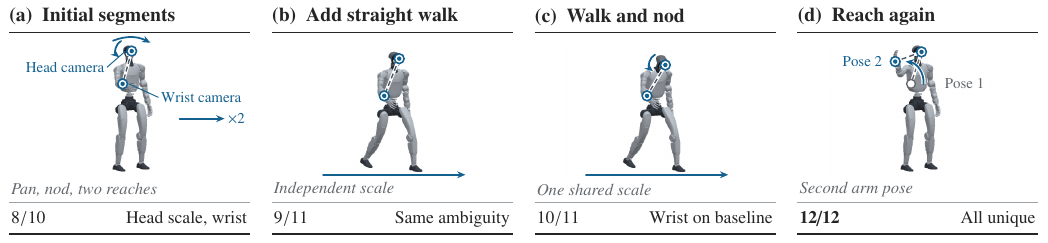}
\caption{The humanoid sequence in Table~\ref{tab:diag}, illustrated with a
Unitree G1+ model.
Blue markers indicate the camera mounts. Dashed lines connect their centers at
each observed pose. The ranks are from the synthetic poses in the table.}
\label{fig:humanoid_diagnostics}
\end{figure*}

\subsection{Stage II: translation and scale QP and SDP}
Let $t\in\R^{3N}$ stack the camera translations and $\alpha\in\R^G$ the unknown scales.
Dividing \eqref{eq:et} by $\sigma$ and stacking all records gives the residual
$w=Dt+V\alpha-a\in\R^{3K}$ with $D\in\R^{3K\times3N}$, $V\in\R^{3K\times G}$,
and $a\in\R^{3K}$. A record in group $g$ contributes the rows
$D_e\in\R^{3\times3N}$, $V_e\in\R^{3\times G}$, and $a_e\in\R^3$,
\begin{equation}\label{eq:DV}
\begin{aligned}
D_{e} &= \sigma^{-1}[\ \cdots\ \underbrace{-R_A}_{i}\ \cdots\ \underbrace{I_3}_{j}\ \cdots\ ],\\
V_{e} &= \sigma^{-1}[\ 0\ \cdots\ \underbrace{\hat R_{X_j}\tlt_B}_{g}\ \cdots\ 0\ ],\qquad
a_e=\sigma^{-1}\tlt_A .
\end{aligned}
\end{equation}
The two endpoint blocks add when $i=j$. Records in the same group place their
visual displacements in the same column of $V$, which ties their lengths to one
scale even when they involve different camera pairs. A record with known scale
$\bar\alpha$ contributes $V_e=0$ and
$a_e=\sigma^{-1}(\tlt_A-\bar\alpha\hat R_{X_j}\tlt_B)$, so metric and
up-to-scale records enter the same problem. The resulting convex QP
$\min_{t,\,\alpha\ge0}\tfrac12\|w\|_2^2$ has the exact SDP form
\begin{equation}\label{eq:sdpt}
\min_{t,\ \alpha\ge 0,\ \tau}\ \tfrac12\tau\quad\text{s.t.}\quad
\begin{bmatrix} I_{3K} & w\\ w^\top & \tau\end{bmatrix}\succeq0,
\end{equation}
where $\tau\in\R$, because the Schur complement enforces $\tau\ge\|w\|_2^2$.
The certificate again compares bounds. Any $u\in\R^{3K}$ with $D^\top u=0$ and $V^\top u\ge0$
is dual feasible and gives the lower bound
\begin{equation}\label{eq:dualt}
d_t(u)=-a^\top u-\tfrac12\|u\|_2^2 .
\end{equation}
The gap $\tfrac12\|w-u\|_2^2+\alpha^\top V^\top u$ closes when $u$ equals the
residual and $\alpha^\top V^\top u=0$.

\section{When Do Routine Segments Suffice?}\label{sec:obs}

A closed gap shows that the computed solution attains the optimal cost. We now
ask when it is also the only solution, that is, when a pool of segments
determines the calibration. Throughout this section we fix the Stage~I rotations,
use the matrices of~\eqref{eq:DV}, and assume exact data with a feasible solution
$(t^\star,\alpha^\star)$, where $\alpha^\star\ge0$.

\subsection{Unique rotations fix the translation part}
\begin{proposition}\label{prop:rot}
If the rotation records of a connected component determine its rotations
uniquely, then with known scales they also determine its translations, that
is, $\mathrm{rank}\,D=3N$.
\end{proposition}
\begin{proof}[Proof sketch]
Unique rotations require loop rotations about two nonparallel axes. With known
scales, a translation error moves along each record as
$\Delta t_{X_j}=R_A\Delta t_{X_i}$, so around every loop it must be left
unchanged by the loop rotation. Only the zero vector is left unchanged by two
rotations about different axes.
\end{proof}
\noindent Any remaining ambiguity therefore involves the scales.

\subsection{The observability test}
\begin{theorem}\label{thm:obs}
A translation or scale is recoverable exactly when no feasible change
$(\Delta t,\Delta\alpha)\in\R^{3N}\times\R^G$ with
\begin{equation}\label{eq:null}
D\,\Delta t+V\,\Delta\alpha=0,\qquad \alpha^\star+\Delta\alpha\ge0
\end{equation}
alters it. All are recoverable when $\mathrm{rank}[\,D\ \ V\,]=3N+G$, and this
condition is also necessary when no scale is zero.
\end{theorem}
\begin{proof}
A solution of \eqref{eq:null} is exactly the difference between two
calibrations that explain the same data. When all scales are positive, a small
step along any null direction stays feasible.
\end{proof}

Theorem~\ref{thm:obs} says whether an invisible change exists. The next result
says what such a change looks like. With exact data, \eqref{eq:et} reads
$b_e=\alpha^\star_g d_e$, where $b_e=R_At_{X_i}+\tlt_A-t_{X_j}$ is the baseline
between the two camera centres and $d_e=R_{X_j}\tlt_B$ its measured direction.
A record therefore fixes the direction of a baseline and leaves its length to
the scale of its segment.

\begin{theorem}[Shifts and enlargements]\label{thm:pivot}
Let $\alpha^\star>0$ and $\mu_g=\Delta\alpha_g/\alpha^\star_g$. A change
$(\Delta t,\Delta\alpha)$ leaves every record intact if and only if each record
$e=(i,j)$ at times $(k,\ell)$ in group $g$ does one of two things.
\emph{Shift.} If its scale is known or $\mu_g=0$, both cameras move by the same
vector in the robot frame, $R_A\Delta t_{X_i}=\Delta t_{X_j}$.
\emph{Enlargement.} If $\mu_g\neq0$, both cameras move away from one point $P$
of the robot frame by the factor $1+\mu_g$, that is,
$t_{X}+\Delta t_{X}=p+(1+\mu_g)(t_{X}-p)$ for each camera, where $p$ is $P$
expressed in that camera's carrier frame at the time of the record.
\end{theorem}
\begin{proof}
One record gives $R_A\Delta t_{X_i}-\Delta t_{X_j}=\Delta\alpha_g d_e$, which is
a shift when the right side vanishes. Otherwise $\Delta\alpha_gd_e=\mu_gb_e$.
Writing $p_i=t_{X_i}-\Delta t_{X_i}/\mu_g$ and
$p_j=t_{X_j}-\Delta t_{X_j}/\mu_g$ and rearranging gives
$R_Ap_i+\tlt_A=p_j$, so $p_i$ and $p_j$ are the same point $P$ of the robot
frame. Each step is reversible.
\end{proof}

Both cases have a direct physical reading. A shift stays invisible because both
ends of each record move alike, as a height error does when a car drives on flat
ground. An enlargement stays invisible because the whole segment grows about
$P$, so every baseline keeps its direction while the scale absorbs its length.
For a single camera, $P$ must stay in place while the robot moves. Monocular
data from a head that pans and nods about the neck thus cannot tell a camera
10\,cm from the neck from one 20\,cm away.

\begin{corollary}[When pooled data suffice]\label{cor:suff}
Assume unique rotations and positive scales.
\begin{enumerate}[label=(\alph*),leftmargin=1.5em,itemsep=1pt,topsep=2pt]
\item \emph{Known scales.} If one camera of a connected component is fixed, all
are fixed.
\item \emph{One camera.} A segment fixes its scale if the robot moves the camera
by a distance that turning alone cannot produce, such as a straight step or a
turn that also travels along its axis. If every turn is about one pivot, as a
head turning about its neck, a camera farther from the pivot with a larger
scale fits the data equally well.
\item \emph{Two cameras.} If camera $j$ is linked to a fixed camera only by
records that pair the two, each record with an unknown scale lets camera $j$
slide along the line joining them. Two records fix camera $j$ if these lines
point in different directions, or if one scale serves both and the two camera
offsets differ.
\item \emph{No propagation.} With unknown scales, one camera can be fixed while
another camera in the same component is not.
\end{enumerate}
\end{corollary}
\begin{proof}
(a)~Each record gives $\Delta t_{X_j}=R_A\Delta t_{X_i}$, so a zero change
propagates. (b)~For a self-loop, \eqref{eq:null} reads
$(I-R_A)\Delta t_X+R_X\tlt_B\Delta\alpha_g=0$. A step has $R_A=I$ and forces
$\Delta\alpha_g=0$. For a turn with axis $u$, multiplying by $u^\top$ leaves
$(u^\top R_X\tlt_B)\Delta\alpha_g=0$, and axial travel makes the coefficient
nonzero. Turns through a common point admit the enlargement of
Theorem~\ref{thm:pivot} about that point. (c)~With $\Delta t_{X_i}=0$, camera $i$ is the point
$P$ of every enlargement, and each cross record gives $\Delta t_{X_j}=-d_k\Delta\alpha_{g(k)}$, a ray along
$d_k=\hat R_{X_j}\tlt_{B_k}$, and such rays share only the origin under the
stated conditions. (d)~Fix camera $i$ by (b) and tie camera $j$ to it by one
synchronous record with its own scale. Then $\mathrm{rank}\,D=6$ but
$\mathrm{rank}[\,D\ \ V\,]=7/8$, and $j$ slides along the baseline.
\end{proof}
\noindent Item (a) is the translation part of~\cite[Th.~3]{wise2026} and
Shah's system~\cite{shah2013}. Item (b) extends Andreff's shared-scale
degeneracy~\cite[Prop.~3]{andreff2001} from turns about the hand origin to turns
about any common point. Two pure turns about intersecting axes therefore remain
ambiguous although they satisfy the assumptions of~\cite[Prop.~5]{andreff2001},
a case excluded by~\cite[Lemma~1]{wise2020}. With separate scales, any two pure
turns are ambiguous. For (c), synchronous records on one rigid link share a
baseline, and cross-time records add new directions unless both cameras lie on
the line of travel, as on a vehicle moving straight.

\begin{table}[t]
\caption{Diagnosing routine data on three platforms}
\label{tab:diag}
\centering\footnotesize
\setlength{\tabcolsep}{2.5pt}
\begin{tabular}{@{}lcl@{}}
\toprule
Pooled data & Rank & Left free\\
\midrule
\multicolumn{3}{@{}l}{\emph{Vehicle, front and side cameras}}\\
Flat drive, one joint frame & 6/8$^{\ast}$ & yaw, height, side cam.\\
\ + ramp in front segment & 7/8 & side cam.\ on baseline\\
\ + side sees front's past view & 9/9 & none\\
\multicolumn{3}{@{}l}{\emph{Quadruped, front and rear cameras}}\\
Flat walk, per-camera odometry & 6/8$^{\ast}$ & yaw, height (both)\\
\ + body pitch and roll (front) & 8/9$^{\ast}$ & yaw, height (rear)\\
\ + rear sees front's past view & 10/10 & none\\
\multicolumn{3}{@{}l}{\emph{Humanoid, head and wrist cameras}}\\
Pan, nod, two reaches, one pose & 8/10 & head scale, wrist\\
\ + separate straight walk & 9/11 & unchanged\\
\ walk and nod in one segment & 10/11 & wrist on baseline\\
\ + reach at a second pose & 12/12 & none\\
\bottomrule
\end{tabular}\\[2pt]
\parbox{\columnwidth}{\scriptsize Rank of $[\,D\ \ V\,]$ / unknowns from exact
synthetic poses. $^{\ast}$Stage~I rotations are not unique.}
\end{table}

\subsection{Diagnosing routine data}\label{sec:screen}
Theorem~\ref{thm:obs} does more than accept or reject a pool, because each
feasible change in \eqref{eq:null} names the cameras, directions, and scale groups that
remain free. Table~\ref{tab:diag} applies the test to routine data from three
platforms. On flat ground, a car turns only about gravity, so the test reports
the classical planar degeneracy in yaw and height. A ramp removes it, and the
test then shows that the side camera, tied to the front camera by one joint
reconstruction, still slides along their baseline. A record in which the side
camera later sees what the front camera saw supplies a second direction. A
quadruped fixes its front camera with a standing pitch and roll and passes the
result to the rear camera through a cross-time record taken after a turn. On a humanoid
(Fig.~\ref{fig:humanoid_diagnostics}),
separate pan and nod segments turn the head about the neck, so the head
camera can move along its offset from the neck while its scales absorb the
change. A
separate walk does not help because it brings its own scale, whereas walking and
nodding in one segment does, and a reach at a second arm pose then fixes the
wrist.

Splitting a scale group retains every ambiguity in \eqref{eq:null} by giving
the new groups the same scale change. Merging groups in common units replaces
$v_g,v_h$ by $v_g+v_h$, and merging or fixing a scale restricts the null space
to $\Delta\alpha_g=\Delta\alpha_h$ or $\Delta\alpha_g=0$, so the nullity cannot
grow. Before either SDP, we screen the rank of $D$, the row count, and the visual
displacement of each unknown scale.

\section{Preliminary Evaluation}

\begin{table}[t]
\caption{Pooling independently scaled reconstructions}
\label{tab:pool}
\centering\footnotesize
\setlength{\tabcolsep}{3pt}
\begin{tabular}{@{}lccc@{}}
\toprule
Method & Gazebo & EuRoC & AUTOLab 01\\
\midrule
Wise1~\cite{wise2020}  & 3.128 / 301.84 & 1.375 / 18.15 & 67.952 / 46.57\\
Wise2~\cite{wise2026}  & 2.174 / 388.97 & 1.414 / 56.05 & 5.905 / 43.09\\
LOM (Wise2 init.)     & 0.495 / 5.44   & 0.366 / 5.00  & 1.321 / 39.31\\
LOM (random init.)    & 0.495 / 5.44   & 0.366 / 5.00  & 6.656 / 40.94\\
\textbf{MEMS-HEC}     & \textbf{0.495 / 5.44} & \textbf{0.366 / 5.00} & \textbf{1.321 / 39.31}\\
\bottomrule
\end{tabular}\\[2pt]
\parbox{\columnwidth}{\scriptsize Mean rotation error (deg) /
translation error (mm). Wise1 and Wise2 fuse single-scale estimates.
LOM is a local solver on the rotation manifold for the same objectives as
MEMS-HEC. Random LOM averages 100 starts.
AUTOLab~01 errors use the supplied DROID calibration.}
\end{table}

The three Gazebo VGGT submaps captured turns about different axes. After
eliminating scales, pooling raised the smallest-to-largest singular-value
ratio of the translation system from $0.0042$ to $0.2452$. Each EuRoC Vicon Room
recording~\cite{euroc} was full rank. Fitting the three together with six
DPVO scales~\cite{dpvo} reduced mean translation error from $14.51$ to
$5.00$\,mm. The relative rotation gaps were $2.48\times10^{-9}$ and
$1.31\times10^{-7}$, respectively. Both lifts had numerical rank one
(threshold $10^{-6}$), and each dual Hessian had one zero eigenvalue.

Because LOM shares the objectives of MEMS-HEC, it separates the effect of the
model from that of global optimization. Whenever LOM reaches the global optimum, its errors
equal those of MEMS-HEC, as on Gazebo and EuRoC and on AUTOLab~01 from the
Wise2 start. From random starts on AUTOLab~01, three of 100 runs stopped at
strict local minima of higher cost, verified with tangent gradients and
Hessians, and the mean error rose to $6.656^\circ$ and $40.94$\,mm. The SDP
bound certified that the MEMS-HEC solution attains the lower cost. The gain over
single-scale baselines therefore comes from the model, and the certificate
secures it independently of the initialization.

\section{Conclusion}
MEMS-HEC turns independently scaled segments of routine motion, including
feed-forward reconstructions, into certified multi-camera calibrations, and its
observability test names the motion to record next.

\clearpage
\begingroup
\footnotesize
\interlinepenalty=10000
\bibliographystyle{IEEEtran}
\bibliography{references}
\endgroup

\end{document}